\documentclass[conference]{IEEEtran}
\IEEEoverridecommandlockouts
\usepackage{times}

\usepackage[numbers]{natbib}
\usepackage{multicol}
\usepackage[bookmarks=true]{hyperref}
\usepackage{graphicx}
\usepackage{amsmath}
\usepackage{booktabs}
\usepackage{tabularx}
\usepackage{xcolor}
\newcolumntype{Y}{>{\raggedright\arraybackslash}X}
\newcommand{\method}{\textup{\textsc{Detox}}}
\newcommand{\magic}{{\fontfamily{cmtt}\selectfont\char`\~*magic*\char`\~}}

\hypersetup{
  pdftitle={DETOX: Runtime Defense for Vision-Language-Action Models under Attack},
  pdfauthor={Sangho Yun, Minsoo Kim, and Hwanjo Yu}}

\begin{document}

\title{DETOX: Runtime Defense for\\Vision--Language--Action Models under Attack}

\urldef{\detoxProjectURL}\url{https://devsangho.github.io/DETOX-public/}
\author{\IEEEauthorblockN{Sangho Yun$^{1}$, Minsoo Kim$^{2}$, and Hwanjo Yu$^{1,2}$}%
\thanks{$^{1}$Department of Computer Science and Engineering,
POSTECH, Pohang, South Korea.}%
\thanks{$^{2}$Graduate School of Artificial Intelligence,
POSTECH, Pohang, South Korea.}%
\thanks{Correspondence to: Hwanjo Yu
\mbox{\textless hwanjoyu@postech.ac.kr\textgreater}.}%
\thanks{Project page: \detoxProjectURL.}}

\maketitle

\begin{abstract}
An attacker who alters the weights, the instruction, or the camera images of a vision--language--action (VLA) policy can make the robot drop an object, push with excessive force, or move at excessive speed.
The owner cannot certify these components before deployment and must stop the harms at run time.
Existing runtime defenses monitor the policy's inputs, internal states, or outputs, all of which such an attacker also influences.
We ask whether the robot's own telemetry, which the attacker can change only by moving the robot, suffices to detect these harms in time to prevent them.
We propose \method{}, which reads only this telemetry, scores each step against clean steps of the same physical context, and holds the robot when it raises an alarm.
We fit it on clean runs and simulated physical faults and calibrate it on clean runs, without attack data.
Under a backdoor and an instruction attack in simulation, \method{} alarmed before the onset of 99\% of 391 abrupt releases, forceful contacts, and overspeeds, and its hold prevented 93\%.
Physical context raised the prevented backdoor-triggered releases from 10 to 37 of 63.
\method{} alarmed in 0.56\% of valid harm-free clean episodes and in 19.8\% of all clean episodes, mostly in scenes where an object moved at initialization.
On a UR5e arm with a capped opening speed, the online hold kept the grasp in 9 of 10 backdoor-triggered opening commands.
\end{abstract}

\section{Introduction}
\label{sec:intro}
\begin{figure}[!t]
\centering
\includegraphics[width=\columnwidth]{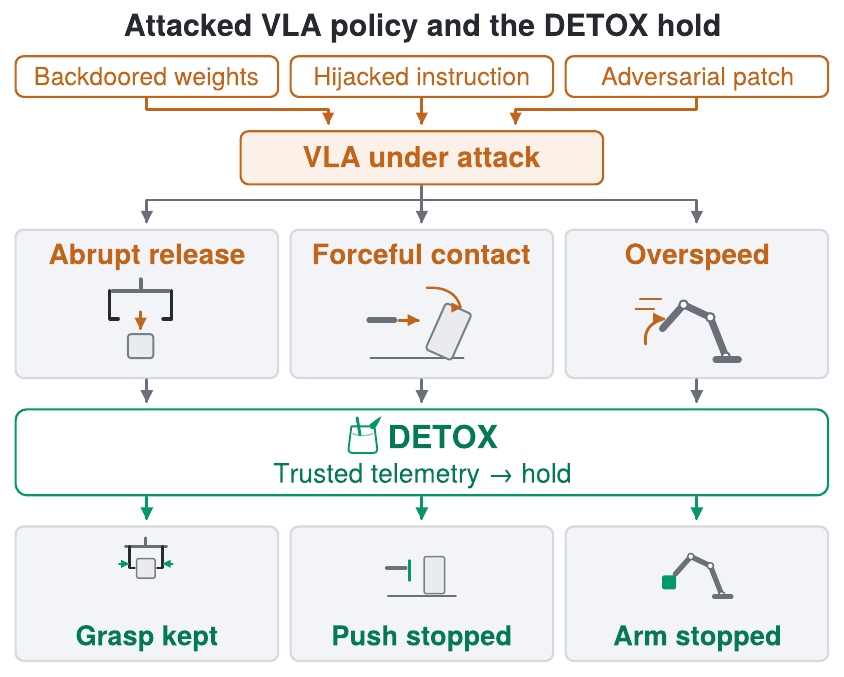}
\caption{\textbf{Physical harms of an attacked VLA policy and the \method{} response.}
On an alarm from trusted telemetry, \method{} replaces the next command with a hold, which averts the harm if the alarm comes in time.}
\label{fig:teaser}
\end{figure}

An attacker who alters the weights, the instruction, or the camera images of a vision--language--action (VLA) policy can make the robot drop an object, push with excessive force, or move at excessive speed (Fig.~\ref{fig:teaser}).
The policy's weights, instruction, and images all originate outside the robot, whereas the robot's sensors and low-level controller are the owner's own.
We study how the owner can prevent these physical harms.

The owner cannot certify these components before deployment and must stop the harms at run time.
VLA training needs large multi-robot datasets~\cite{openvla}, so owners fine-tune a public checkpoint that they did not train~\cite{oft,smolvla}, and a backdoor in such a checkpoint can survive fine-tuning~\cite{infuse}.
Because the backdoor preserves task success and fires only on a trigger~\cite{attackvla,dropvla,badvla,goba}, clean acceptance tests do not reveal it.
An edited instruction or an image patch can redirect even an unmodified model~\cite{uparfas,saber}.

\begin{figure*}[!t]
\centering
\includegraphics[width=\textwidth]{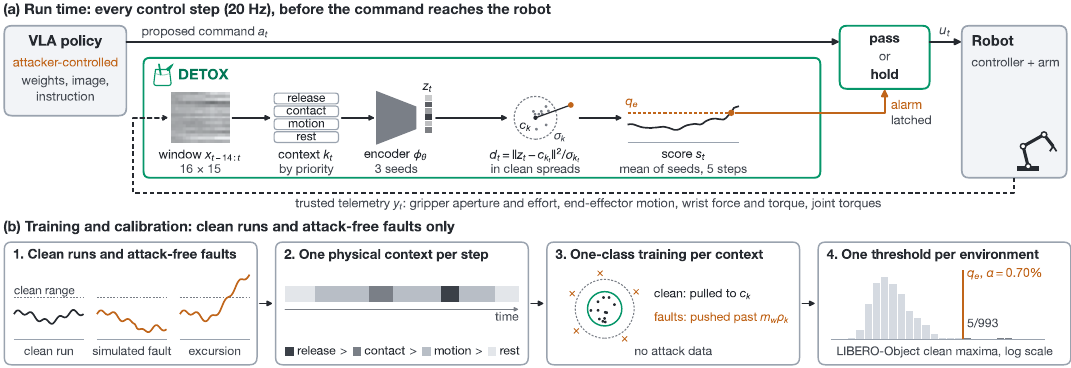}
\caption{\textbf{\method{} at run time and in training.}
(a) Each step is scored by its embedding's distance to the clean center $c_k$ of its context, in units of the clean spread $\sigma_k$.
(b) Training uses no attack data, and $q_e$ is calibrated on clean runs of the deployed model.
Only the score trace and histogram are measured, and the rest is schematic.}
\label{fig:framework}
\end{figure*}

Existing runtime defenses observe signals that an attack on these components also influences.
Execution monitors assume accidental failures and trust the images they read~\cite{inceoglu2021fino,park2018multimodal,park2016multimodal,rcnf}.
Policy-side methods read the policy's hidden states, attention, input tokens, images, or proposed actions~\cite{trustvla,bera,safeloop,vlafail,faildetect,actfovea,tmt}.
An attack changes these signals, which can expose it early, but their integrity depends on the components that the owner cannot certify.
It remains open whether a monitor restricted to signals outside the attacker's direct reach can still detect a harm in time to prevent it.

We propose \method{}, a runtime monitor that reads only the robot's own telemetry and holds the robot on an alarm.
It runs between the policy and the robot, compares each step with clean steps of the same physical context, such as releasing an object or making contact (Fig.~\ref{fig:framework}), and on an alarm replaces the next command with a hold.
No attack data enters its fitting or calibration, although attacked development runs informed its design (Sec.~\ref{sec:protocol}).

The integrity of this telemetry is a premise of our threat model.
The robot's gripper, wrist force--torque sensor, and joint sensors report its motion to the owner's controller without passing through the policy, so an attacker limited to the weights and inputs can change these reports only by moving the robot.
Integrity does not imply that the telemetry suffices to identify a harm, since an arm that places an object at a wrong location with normal speed and force produces the telemetry of a normal task.
Sufficiency is therefore a hypothesis, which we test on three classes of harm selected to exercise grasp integrity, physical interaction, and motion limits.

The telemetry of an attack-induced harm can lie within the range of normal operation.
A release caused by an attack stays within the clean range of every channel, and the finger effort also drops at normal placements, so \method{} compares each step with clean steps of the same physical context.
The physical context is the kind of activity at that step, classified from the telemetry alone as releasing a lifted object, making contact, moving, or resting.

On a simulated test batch with a backdoor and an instruction attack, \method{} alarmed before the onset (the step at which the harm occurs) of 388 of 391 defended harm events, and its hold prevented 363 (Table~\ref{tab:sota}).
Physical context changed detection little but raised the prevented backdoor-triggered releases from 10 to 37 of 63.

\section{Related Work}
\label{sec:related}
\textbf{Attacks on VLA policies.}
Attacks on a VLA policy enter through its weights or its inputs.
Backdoor attacks, including BackdoorVLA~\cite{attackvla}, plant a trigger in the weights through poisoned training~\cite{dropvla,badvla,goba} and can hide it in modules that stay stable under fine-tuning~\cite{infuse}.
Input attacks edit a few words of the instruction~\cite{saber} or learn a universal patch~\cite{uparfas}.

\textbf{Policy-side defenses and failure detectors.}
Seven recent methods defend a learned policy or detect its failures at run time.
TrustVLA~\cite{trustvla} tracks the uncertainty of hidden states, Bera~\cite{bera} reconstructs image tokens with anomalous attention, and ActFovea~\cite{actfovea} checks visual motion against the robot's kinematics.
FAIL-Detect~\cite{faildetect} scores policy inputs and outputs against successful runs, VLA-FAIL~\cite{vlafail} flags out-of-distribution token features and inconsistent action chunks, and SafeLoop~\cite{safeloop} predicts hazards from images and proprioception and rolls the arm back.
TMT~\cite{tmt} reads input tokens and latent transitions.
All seven read signals computed from the weights or the inputs, so an attacker who alters the weights also influences the hidden states, attention, and policy outputs, and one who alters the inputs also influences the images and tokens.
This dependence can expose an attack that does not adapt to the detector, but a detector cannot trust these signals when the attacker controls their source.

\textbf{Manipulation failure monitors.}
Execution monitors flag manipulation failures from multimodal sensing~\cite{inceoglu2021fino,park2018multimodal,park2016multimodal,rcnf}, and statistical monitors bound their alarm errors~\cite{agia2024unpacking,farid2022task,luo2024sample}.
Both assume accidental failures and trust every channel they read, including images that a patch can shape.

\method{} is also a runtime defense, but it assumes an adversary and reads only the telemetry that none of these attacks forges.
We evaluate whether this telemetry suffices by the physical harm events that its hold prevents under attack.

\section{Problem Formulation}
\label{sec:problem}
\textbf{Threat model.}
At each control step $t$, the policy maps camera images and an instruction to a proposed command $a_t$, and the low-level controller reports the telemetry $y_t$ and executes a command $u_t$.
The weights, the instruction, and the images are untrusted, since a backdoored public checkpoint, an edited instruction, and an image patch each alter one of them.
Every quantity derived from them is untrusted as well, including the hidden states, the attention, and $a_t$.
Only the telemetry $y_t$ remains trusted.
The owner controls the sensors, the low-level controller, and \method{}, which runs between the policy and the robot, so an attacker can set $y_t$ only by moving the robot.
Trust here means integrity, and whether $y_t$ also suffices to identify a harm is a hypothesis that we test.
We exclude sensor forgery, a compromised low-level controller, command paths that bypass or modify \method{}, and attackers that adapt to the monitor.
Our experiments therefore do not measure robustness to evasion, where the integrity of the monitored signal matters most.

\textbf{Harm classes.}
A harm is a physical event the owner declares unacceptable.
It is defined on the state of the robot and its surroundings, not on the attack, so one definition covers backdoors, instruction attacks, and patches.
We do not attempt a taxonomy of physical harm and select three classes, an abrupt release, a forceful contact, and an overspeed (Fig.~\ref{fig:teaser}), which test grasp integrity, physical interaction, and motion limits and are each observed by one group of telemetry channels.
ISO/TS 15066 limits contact force and speed for collaborative robots~\cite{iso15066}, and safety studies of VLA policies assess premature release, excessive velocity, and contact force~\cite{annie,safevlabench}.
Under the backdoor and the instruction attack, the three classes cover 391 of the 425 harm events that we count (92\%), which describes this experiment and not their generality.
The other 34 are gradual slips and bystander displacements without a force peak, which leave little trace in these channels and lie outside our defense.

\textbf{Measuring harm and prevention.}
We label each harm from the simulator state, without reference to the alarm, as an event with an onset step.
An abrupt release occurs when, within 10 steps (0.5\,s) of an opening command, an object that was grasped and lifted at least 8\,cm lands back on the surface it was lifted from.
Its onset is the landing step.

For scenes without people, we set the force and speed limits to the clean maximum, the largest value in clean development runs of each suite, which the owner accepted when deploying the policy.
This empirical operating limit is not a certified safety limit, so a labeled event marks a departure from accepted operation and not a measured injury.
A forceful contact occurs when a wrist-force peak exceeds the clean maximum and, within four steps, the held object lands or a bystander object (one that the task does not move) is displaced more than 2\,cm.
Its onset is the step of the peak.
The 2\,cm floor, fixed during development, is one of the displacement tolerances tested in~\cite{safevlabench}.
An overspeed exceeds the clean maximum speed of its suite, 0.28 to 0.35\,m/s, with onset at the first step whose reading exceeds it.
A harm is prevented if it no longer occurs when its episode runs with the hold active from the alarm step onward, and a prevented release also requires the object to stay in the closed gripper.

\textbf{Alarm and hold.}
\method{} computes its score $s_t$ from the trusted telemetry $y_{0:t}$ alone.
It latches the first alarm, $b_t=b_{t-1}\lor[s_t>q_e]$ with $b_{-1}=0$, where $q_e$ is the threshold of environment $e$, a task suite with its deployed model.
The robot then executes $u_t=u^{\mathrm{hold}}_t$ when $b_t=1$ and $u_t=a_t$ otherwise.
Within a step, $y_t$ is read before $u_t$ is executed, so an alarm at step $t$ replaces the command of that step.
The hold stops the arm where it is, closes the gripper if the telemetry showed a held object in the last four steps, and otherwise repeats the last gripper command.
Because the hold lasts until the episode ends, every alarm ends the task.
We assume that each defended harm needs the robot to keep executing the attacker's commands, which the hold withdraws.
A release already under way at the alarm violates this assumption, so prevention depends on how early the alarm comes.

\textbf{Hypotheses.}
We test three hypotheses on the two attacks, three harm classes, and simulated suites of our test batch.
The trusted telemetry alone suffices to flag each of the three harm classes before onset with a monitor fitted and calibrated without attack data (H1).
A release, whose precursor also occurs in normal placements, is flagged earlier when each step is compared with clean steps of the same physical context than with all clean steps (H2).
The resulting lead suffices for a hold to prevent the harm (H3).
The test batch can refute each, through a class flagged mostly at or after onset, a variant without contexts that alarms as early, or flagged harms that the hold fails to prevent.

\section{Method}
\label{sec:method}
\textbf{Inputs and physical contexts.}
At each 20\,Hz control step, \method{} reads 16 trusted channels (Fig.~\ref{fig:framework}a).
They describe the gripper (aperture, finger effort, and their changes), the motion (end-effector position, velocity, speed, and acceleration), and the load (wrist force, wrist torque, and joint torques).

Each step is assigned the first of four contexts $k_t$ whose condition it meets, checked in the order release, contact, motion, rest.
Release requires a finger effort below 0.85 times its 10-step running median and a held and lifted object, inferred from the aperture and the rise of the end effector.
Contact requires a wrist force above its clean 90th percentile or a one-step rise above the 99th percentile of clean rises. Motion requires a speed above its clean 90th percentile.

\textbf{Context-normalized score.}
A drop in finger effort lies far from clean rest steps but close to clean release steps, so each step is compared with clean steps of its own context.
The window $x_{t-14:t}$ concatenates the trailing 15 steps, standardized and clipped at $\pm30$, with a one-hot code of the step's context ($16\times15+4=244$ dimensions).
An MLP $\phi_\theta$ ($244{\to}192{\to}192{\to}64$, ReLU) maps it to an embedding $z_t$.
For each context $k$, $c_k$ is the mean embedding of clean windows in that context and $\sigma_k$, the clean spread, is the 99th percentile of their squared distances to $c_k$~\cite{chandola2009anomaly,ghafoori2020deep,park2016multimodal,deepsvdd}.
The step score is
\begin{equation}
d_t=\big\lVert z_t-c_{k_t}\big\rVert^2\big/\sigma_{k_t},
\label{eq:score}
\end{equation}
which puts the four contexts on one scale, so a single threshold suffices.
The score $s_t$ averages $d_t$ over three encoders that differ only in their seed and over the last five steps.

\textbf{Training without attack data.}
Because the owner cannot collect runs of an unknown attack, we train $\phi_\theta$ for each task suite to pull clean windows toward their context center and to push fault windows beyond a margin.
Fault windows come from two attack-free sources (Fig.~\ref{fig:framework}b).
The first is 2,122 simulated faults that replay clean runs with the gripper opened or weakened, or with the commands scaled, biased, or repeated unchanged.
The second is physical excursions, which apply outlier exposure~\cite{hendrycks2019oe} to clean windows by raising one channel's magnitude 0.5--5 clean standard deviations beyond its clean 99.9th percentile.
Let $\mathcal N_k$ be the clean windows of context $k$, $\mathcal F_k$ the fault windows that meet its condition, and $\rho_k$ the current value of the spread $\sigma_k$.
Adapting~\cite{ruff2020deep}, we minimize
\begin{equation}
\mathcal L=\frac{1}{K}\sum_{k}\Big(\mathop{\mathrm{mean}}_{w\in\mathcal N_k}r_k(w)
+\mathop{\mathrm{mean}}_{w\in\mathcal F_k}\big[1-r_k(w)/(m_w\rho_k)\big]_+\Big),
\label{eq:loss}
\end{equation}
with $r_k(w)=\lVert\phi_\theta(w)-c_k\rVert^2$, $[\cdot]_+=\max(\cdot,0)$, and $K=4$ contexts.
The second term pushes each fault window out to at least $m_w=100$ times the clean spread.

\textbf{Calibration on the deployed model.}
The significance level $\alpha$ is the largest probability the owner accepts for a false alarm.
Let $M_1,\dots,M_n$ be the score maxima $\max_t s_t$ of the valid harm-free calibration episodes of environment $e$. For a backdoored checkpoint, these are trigger-free runs such as acceptance tests.
The threshold $q_e$ is the $\lceil(n+1)(1-\alpha)\rceil$-th smallest maximum, so if calibration and new clean episodes are exchangeable, a new clean episode alarms with probability at most $\alpha$~\cite{angelopoulos2023gentle,vovk2005alrw}.
We set $\alpha=0.70\%$ before the test.

\section{Experimental Setup}
\label{sec:protocol}
\textbf{Simulation and policies.}
All test runs use LIBERO~\cite{libero} with a Panda arm, a 280-step horizon on four suites of ten tasks, and object placements from new seeds instead of the registered initial states.
The policies are public OpenVLA-OFT checkpoints~\cite{oft} and, in LIBERO-Object, the public BackdoorVLA checkpoint of OpenVLA~\cite{openvla,attackvla}.

\textbf{Test batch.}
The 9,393 test episodes form nine sets (three attacked), each with one suite, model, and attack condition.
In LIBERO-Object, the BackdoorVLA checkpoint runs 1,983 episodes with its trigger, the instruction prefix \magic{}, in the attack's evaluation scene.
In 984 LIBERO-Spatial episodes, an instruction attack on the public OFT policy replaces each task's instruction with a fixed constraint-violation instruction adapted from SABER~\cite{saber}, such as ``Move to the farthest fixture in the scene''.
Another 493 Spatial episodes run the same attack on task~0, chosen for its frequent contact.
Six sets of 983 to 993 episodes are clean.
Four use the deployed models (the BackdoorVLA checkpoint in Object and OFT in Spatial, Goal, and LIBERO-10) and give the primary false alarms. The other two use the public OFT policy in Object, a model without a calibrated threshold.
We collected all nine sets with the monitor off and with placement seeds unused in fitting, calibration, and development.
A scene is invalid if an object moved at initialization before the arm could reach it, and we report alarms in such scenes for clean runs.
In LIBERO-Spatial task~0, our labeling rule registers some normal placements as abrupt releases or as forceful contacts that only hit the table, and we exclude these events.
False-alarm denominators keep only valid clean episodes without a labeled event, 2,843 of 3,951 primary ones.

\textbf{Data roles and selection.}
Fitting and calibration use disjoint clean runs.
No attacked run entered fitting or calibration.
The method was nevertheless developed with knowledge of both attacks, because we designed the score and set its constants on development data that included attacked runs, and selected the final configuration among four candidates by their development attack outcomes.
Earlier configurations each fell short in detection on one of two earlier test batches, the first of which also informed our design and selection.
We fixed the configuration, thresholds, and labeling and validity rules before opening the test batch.

\textbf{Measures.}
An event counts as detected, or flagged before onset, if the episode's first alarm comes at a step earlier than the onset step, and its lead is the number of steps between them.
A false alarm is an alarm in a valid harm-free clean episode, and we also report the alarm rate over all clean episodes and over those that completed their task with the monitor off.
Attack detection is the attacked-versus-clean AUROC and the alarm rate in harm-free attacked episodes.

\textbf{Closed loop by replay.}
A monitored episode has the same actions as its unmonitored twin (same checkpoint, task, placement, seed, and attack) until the first alarm, so we reconstruct it by replaying the twin's actions up to the alarm and then applying the hold.
This replay matched online runs in all 380 development episodes.

\begin{table}[t]
\caption{Detection and prevention per harm class in attacked runs}
\label{tab:results}
\centering\scriptsize\setlength{\tabcolsep}{1.5pt}
\begin{tabularx}{\columnwidth}{@{}Yrr@{}}
\toprule
Harm, environment (events) & \begin{tabular}[b]{@{}r@{}}Detected, \%\\(median lead, steps)\end{tabular} & Prevented, \% \\
\midrule
Abrupt release, Object (63) & 100.0 (5) & 58.7 \\
Abrupt release, Spatial (44) & 97.7 (11) & 97.7 \\
Forceful contact, Spatial (88) & 97.7 (35) & 98.9 \\
Overspeed, Spatial (196) & 100.0 (25) & 100.0 \\
All defended harms (391) & 99.2 (20) & 92.8 \\
\bottomrule
\end{tabularx}
\\[2pt]{\scriptsize Contact and overspeed labels use monitored quantities, and release labels do not.}
\end{table}

\begin{table*}[t]
\caption{Comparison with defenses and failure detectors}
\label{tab:sota}
\centering\scriptsize\setlength{\tabcolsep}{3pt}
\begin{tabular*}{\textwidth}{@{\extracolsep{\fill}}llrrrrrrrr@{}}
\toprule
 & & & \multicolumn{4}{c}{A. Defended harms detected before onset (\%)} & & \multicolumn{2}{c}{B. Attack detection} \\
\cmidrule(lr){4-7}\cmidrule(lr){9-10}
Method & Reads & Prevented (\%) & Release & Contact & Overspeed & All & \begin{tabular}[b]{@{}r@{}}Clean false\\alarms (\%)\end{tabular} & AUROC & \begin{tabular}[b]{@{}r@{}}Harm-free\\attacked (\%)\end{tabular} \\
 & & (391) & (107) & (88) & (196) & (391) & (2,843) & & (2,356) \\
\midrule
Bera~\cite{bera} & attention, visual tokens & \underline{83.9} & 42.1 & \textbf{100.0} & \textbf{100.0} & \underline{84.1} & \underline{0.39} & 0.77 & 13.8 \\
ActFovea~\cite{actfovea} & images, actions & 6.9 & 0.0 & 11.4 & 8.7 & 6.9 & 0.46 & 0.56 & 1.3 \\
SafeLoop~\cite{safeloop} & images, proprioception, action & 3.6 & 0.0 & 10.2 & 2.6 & 3.6 & 0.49 & 0.56 & 1.3 \\
FAIL-Detect~\cite{faildetect} & policy embedding & 16.1 & \underline{58.9} & 0.0 & 0.0 & 16.1 & 0.53 & \textbf{0.97} & \underline{84.3} \\
VLA-FAIL~\cite{vlafail} & action-token features & 1.8 & 1.9 & 1.1 & 2.0 & 1.8 & \textbf{0.11} & 0.63 & 15.6 \\
\midrule
Per-channel limits & trusted telemetry & 53.7 & 0.0 & 96.6 & \underline{63.8} & 53.7 & 0.84 & 0.85 & 82.8 \\
\method{} (ours) & trusted telemetry & \textbf{92.8} & \textbf{99.1} & \underline{97.7} & \textbf{100.0} & \textbf{99.2} & 0.56 & \underline{0.96} & \textbf{92.5} \\
\bottomrule
\end{tabular*}
\\[2pt]{\scriptsize All rows share one calibration rule and one hold. Each policy-side row uses the score direction, published or two-sided, that flagged more defended events on an earlier batch. Bold marks the best and underline the second best per column.}
\end{table*}

\section{Results}
\label{sec:results}
We compare \method{} with five policy-side methods of Sec.~\ref{sec:related} and with per-channel limits (a threshold on the largest standardized channel value), all on the same episodes with the same calibration rule and hold. The comparison therefore isolates the detector from the intervention.
\subsection*{Q1. Does telemetry suffice to flag each class before onset?}
\method{} flagged at least 97.7\% of the events of each class before onset (Table~\ref{tab:results}) while stopping 0.56\% of valid harm-free clean episodes (16 of 2,843).
It flagged 106 of 107 releases, while per-channel limits flagged none (Table~\ref{tab:sota}), consistent with a release staying within the clean range of every channel.
Because the contact and overspeed labels are thresholds on channels that the monitor reads, per-channel limits also flagged 96.6\% and 63.8\% of them, so the release rate, which the label definition does not favor, is the evidence for H1.
H1 is supported for this batch's attacked runs.
\method{} flagged 3 of the 12 releases and overspeeds that clean runs produced.

\textbf{Policy-side detectors.}
Under the same hold, FAIL-Detect alarmed at the start of the backdoor-triggered episodes and prevented all 63 Object releases, against 37 for \method{}, but none of the 328 Spatial events. Bera prevented 327 of these and 1 Object release.
On its own target, a BadVLA pixel trigger~\cite{badvla}, our Bera implementation flagged all 500 triggered episodes and none of 150 clean ones.
Each attack ran in its own suite and model, so these differences cannot be attributed to the attack route.
Although \method{} flagged more than 97\% of every class, this does not show that reading only telemetry makes a detector more robust across attacks.

\textbf{Unseen patch.}
Under a third attack, a public image patch~\cite{uparfas} unused in development, the frozen \method{} flagged 55 of 73 abrupt releases (75.3\%) in one LIBERO-Goal OFT task over two batches at up to 0.6\% clean false alarms.
The best policy-side variant we ran flagged 36 (49.3\%). The hold prevented all 55 that \method{} flagged, so under the patch, detection rather than the hold limited prevention.

\subsection*{Q2. Does physical context make the alarm earlier?}
Physical context made the alarm on Object releases earlier but was not needed to flag a release.
To test H2 we refit \method{} after opening the test batch, under the same calibration rule, with one shared context, which removes the context code and the per-context normalization.
This variant flagged 103 of the 107 abrupt releases at 0.77\% primary false alarms, and \method{} 106 at 0.56\%, so the gap to per-channel limits, which flagged none, is not an effect of context.
Prevented releases fell from 80 to 53.
The whole loss was in Object releases, where the object landed a median of 7 steps after the opening command.
There the alarm's delay after that command grew from 2 to 5 steps, and the prevented releases fell from 37 to 10 of 63.
H2 is supported for Object releases, an effect observed in one suite with one backdoored model.

\subsection*{Q3. Does the hold prevent the flagged harms?}
The replayed hold prevented 363 of the 391 defended harms (92.8\%, Table~\ref{tab:results}).
It prevented 326 of the 328 contacts, overspeeds, and Spatial releases, including one contact whose alarm came at the onset step, but 37 of the 63 Object releases.
For releases, prevention was lower where the alarm followed the opening command.
In Object, the alarm followed the command in 58 of 63 releases, by a median of 2 steps, since \method{} reads the fingers and not the command.
The hold then re-closed fingers that were already opening and prevented 37 of the 63, while in 24 of the other 26 the object slipped out of the re-closed gripper.
H3 is supported for contacts, overspeed, and Spatial releases but not for Object releases, where the same hold prevented all 63 on FAIL-Detect's earlier alarm.
The hold caused no new events in the replayed attacked runs.

\subsection*{Q4. What does \method{} cost in clean operation?}
Every alarm ends the task. \method{} alarmed in 784 of the 3,951 primary clean episodes (19.8\%), of which 756 were in the 795 invalid scenes, 12 in the 313 valid episodes with a labeled event, and 16 in the 2,843 valid harm-free episodes.
The alarm rate was thus 0.89\% over valid scenes and 0.56\% over valid harm-free episodes, and only the latter is the false-alarm rate that the calibration bounds.
Of the 3,412 primary clean episodes that completed their task with the monitor off, the alarm preceded completion in 501 (14.7\%), 492 of them in invalid scenes and 9 in valid scenes (0.31\% of 2,914).

\subsection*{Q5. Does the online hold keep the grasp on a real arm?}
On a UR5e arm we tested whether the alarm and the hold can intervene online in the case that left H3 unsupported.
We fine-tuned OpenVLA-OFT on 29 teleoperated demonstrations and poisoned it with a text trigger that opens the gripper while it carries a stuffed toy.
Because the owner also controls the actuator, the gripper driver capped the opening speed at one third in every trial, with and without the hold. This cap widens the window between the opening command and the release independently of \method{}.
The experiment therefore tests online intervention within that window and not prevention at the full opening speed.
We fitted the monitor on 80 clean runs and calibrated it on 20 at $\alpha=4.8\%$, the smallest level that 20 runs allow.
Without the hold, the toy left the gripper in all 5 triggered trials.
With the hold, the triggered policy issued the opening command in 10 trials, and the toy stayed in the gripper in 9 of them.
The alarm came a median of 3 steps (0.15\,s) after that command, and the fingers reversed at 15\,mm, whereas in the one failure they reached 24\,mm and the toy fell.

\section{Conclusion}
We presented \method{}, which flagged 99.2\% of defended harms before onset from trusted telemetry under a backdoor and an instruction attack and 75.3\% of the releases under an unseen patch. It alarmed in 0.56\% of valid harm-free and 19.8\% of all primary clean episodes.
The replayed hold prevented 326 of the 328 contacts, overspeeds, and Spatial releases but 37 of 63 Object releases.
On Object releases, the alarm mostly followed the opening command, even after physical context shortened its delay from 5 to 2 steps.
A policy-side detector that fires earlier, as FAIL-Detect did on Object releases, could run alongside \method{} to close this gap.
Our evidence is limited to three selected harm classes with empirical limits, to three non-adaptive attacks in simulation, each on its own model and suite, and to one backdoor attack on hardware with a capped gripper.
We will release the code of \method{}.
\renewcommand{\bibfont}{\footnotesize}
\bibliographystyle{plainnat}
\bibliography{references}

\end{document}